\documentclass[11pt]{article}

\usepackage{acl}

\usepackage{times}
\usepackage{latexsym}
\usepackage{amsmath}

\usepackage[T1]{fontenc}

\usepackage[utf8]{inputenc}

\usepackage{microtype}

\usepackage{inconsolata}

\usepackage{graphicx}
\usepackage{hyperref} 
\hypersetup{
colorlinks   = true,
citecolor    = blue,
urlcolor    =  blue
}
\usepackage{tcolorbox}
\tcbuselibrary{breakable,skins}

\usepackage{ifthen}
\usepackage{todonotes}
\newboolean{reviewmode}
\setboolean{reviewmode}{true}   

\newcommand{\colBlock}[2]{%
  \definecolor{#1color}{HTML}{#2}%
  \expandafter\newcommand\csname #1\endcsname[1]{%
    \ifthenelse{\boolean{reviewmode}}%
      {\textcolor{#1color}{ [\textbf{#1}] ##1}}%
      {}%
  }%
  \expandafter\newcommand\csname #1todo\endcsname[1]{%
    \ifthenelse{\boolean{reviewmode}}%
      {\todo[color=#1color]{\csname #1\endcsname{\footnotesize ##1}}}%
      {}%
  }%
}

\colBlock{nds}{ca5800}
\colBlock{Thisen}{fb1010}

\title{Evaluating Sparse, Dense, and Hybrid Retrieval-Augmented Generation for Sinhala Question Answering}

\author{
  Aneegha Thithiesha Mahabaduge \\
  College of Computing \\
  Georgia Institute of Technology \\
  Atlanta, GA, USA \\
  \texttt{amahabaduge3@gatech.edu}
  \And
  Nisansa de Silva \\
  Department of Computer Science \\
  and Engineering, University of Moratuwa \\
  Moratuwa, Sri Lanka \\
  \texttt{nisansa@cse.mrt.ac.lk}
}

\begin{document}
\maketitle

\begin{abstract}
Retrieval-Augmented Generation (RAG) can improve question answering by providing language models with relevant external context, but its effectiveness for Sinhala remains underexplored. This study evaluates sparse, dense, and hybrid retrieval strategies for Sinhala question answering across three datasets: \texttt{SQAD}, \texttt{SiQuAD}, and \texttt{SinhalaMMLU}. We compare \texttt{BM25}, dense retrieval using \texttt{BGE-M3}, and hybrid retrieval, alongside no-retrieval and oracle conditions where applicable, and evaluate downstream generation using three language models. On \texttt{SQAD} and \texttt{SiQuAD}, \texttt{BGE-M3} substantially outperformed \texttt{BM25}, while hybrid retrieval achieved the strongest overall retrieval performance. Hybrid retrieval also generally achieved the best non-oracle generation performance across all three datasets. Paired bootstrap analysis found that 87 of 126 generation-level comparisons were statistically significant, with hybrid retrieval outperforming the no-retrieval baseline in all 27 comparisons. Oracle retrieval significantly outperformed hybrid retrieval in 16 of 18 comparisons where available, indicating that retrieval errors remain an important limitation. Human evaluation further highlighted the limitations of automatic lexical metrics for Sinhala answers. These findings demonstrate the importance of retrieval quality for Sinhala RAG.
\end{abstract}

\section{Introduction}

Large language models (LLMs) have achieved strong performance across a wide range of natural language processing tasks, but they can still generate factually incorrect information or rely on outdated knowledge when answering knowledge-intensive questions. Retrieval-Augmented Generation (RAG) addresses this problem by retrieving relevant external documents and providing them as additional context during generation \cite{lewis-etal-2020-retrieval}. However, the effectiveness of RAG systems depends heavily on the quality of the retrieved context. Understanding how retrieval strategies affect downstream generation is therefore an important research problem.

RAG has been widely studied for English and other high-resource languages, while research for low-resource languages remains more limited \cite{ipa-etal-2025-empowering}. This is particularly the case for Sinhala. Recent work has introduced Sinhala language resources and language models \cite{ranasinghe-etal-2025-sinhala}, but systematic comparisons of retrieval strategies for Sinhala RAG remain limited~\cite{de2026survey}. It is also unclear how differences in retrieval quality affect generated answers.

To address this gap, we evaluate sparse retrieval (\texttt{BM25}), dense retrieval, and hybrid retrieval, alongside no-retrieval and oracle baselines where applicable. 
We conduct experiments on three Sinhala question
answering datasets: \texttt{SQAD}~\citep{hansaka2025sqad},
\texttt{SiQuAD}~\citep{ranasinghe2025sinhalaqa}, and
\texttt{SinhalaMMLU}~\citep{pramodya-etal-2025-sinhalammlu},
using three language models.
 We evaluate retrieval performance, downstream answer quality, and statistical significance through paired bootstrap testing. We further examine corpus-size sensitivity, the number of retrieved passages, and the reliability of automatic evaluation metrics through human annotation.

Our results show that dense retrieval substantially improves over \texttt{BM25} on \texttt{SQAD} and \texttt{SiQuAD}, while hybrid retrieval achieves the strongest overall retrieval performance. Retrieval augmentation also consistently improves generation over the no-retrieval baseline across all three datasets. However, the remaining gap to oracle retrieval and the limitations of lexical evaluation metrics highlight opportunities for improving Sinhala RAG systems. Overall, this study provides a systematic comparison of retrieval strategies and their effects on downstream Sinhala question answering.

\section{Literature Review}

\subsection{Retrieval Strategies for Retrieval-Augmented Generation}

Retrieval plays an important role in RAG because the quality of generated answers often depends on the context provided to the language model. Sparse retrieval methods such as \texttt{BM25} are widely used because they efficiently match terms between queries and documents \cite{lewis-etal-2020-retrieval,robertson-zaragoza-2009-bm25}. However, lexical matching can struggle when relevant documents express the same ideas using different words. Dense retrieval addresses this limitation by representing questions and documents as vector embeddings and retrieving them based on semantic similarity.

Dense Passage Retrieval (DPR) demonstrated the effectiveness of learned representations for open-domain question answering \cite{karpukhin-etal-2020-dense}. Subsequent approaches have explored different retrieval strategies, including hypothetical document embeddings for zero-shot retrieval \cite{gao-etal-2023-precise} and Beam Retrieval for multi-hop question answering \cite{zhang-etal-2024-end}. \citet{wiratunga-etal-2024-cbr} introduced CBR-RAG, which uses case-based reasoning to retrieve examples for legal question answering. Their results showed that retrieval representations and similarity methods can affect both retrieval effectiveness and generated answer quality.

Hybrid retrieval combines lexical matching with semantic similarity. Comparisons of retrieval methods suggest that performance can vary depending on the dataset and task \cite{alushi-etal-2026-comprehensive}. This motivates evaluating sparse, dense, and hybrid retrieval under the same experimental conditions.

\subsection{RAG for Low-Resource Languages}

While most RAG research has focused on high-resource languages such as English, recent studies have explored its use in languages with fewer available resources. These settings introduce challenges related to limited training data, knowledge sources, and language-specific resources.

For example, \texttt{TraSe} explored retrieval-augmented generation for Bangla and evaluated the reasoning capabilities of large language models \cite{ipa-etal-2025-empowering}. Work on Khmer question answering compared several dense retrieval models and found \texttt{BGE-M3} to perform best among the evaluated retrievers \cite{ros-etal-2026-khmer}. These studies suggest that retrieval augmentation can be useful for low-resource languages, although its effectiveness depends on the retrieval method and evaluation setting. \citet{asai2021cora} introduced \texttt{CORA}, which combines cross-lingual dense retrieval with multilingual answer generation. Unlike \texttt{CORA}, our work compares sparse, dense, and hybrid retrieval using Sinhala-language evidence.

\subsection{Sinhala Question Answering and Research Gap}

Sinhala NLP resources have improved considerably in recent years. Datasets such as \texttt{SQAD} and \texttt{SiQuAD} support the evaluation of Sinhala question answering, while \texttt{SinhalaMMLU} provides a broader benchmark covering multiple subjects \cite{pramodya-etal-2025-sinhalammlu}. Previous work has explored Sinhala question answering, ranging from earlier corpus-based systems to more recent multilingual and multimodal benchmarks \cite{de2026survey}. However, RAG for Sinhala remains relatively underexplored. In particular, there is limited systematic evidence comparing sparse, dense, and hybrid retrieval and examining how these methods affect downstream generation across multiple datasets and language models.

\section{Methodology}

\subsection{Experimental Overview}

We evaluate sparse, dense, and hybrid retrieval strategies for Sinhala question answering using three datasets: \texttt{SQAD}, \texttt{SiQuAD}, and \texttt{SinhalaMMLU}. \texttt{BM25} is used for sparse retrieval, while multiple multilingual embedding models are compared for dense retrieval. We also examine no-retrieval and oracle conditions to understand how access to supporting context affects answer generation.

\begin{figure*}[!htb]
    \centering
    \includegraphics[width=\textwidth]{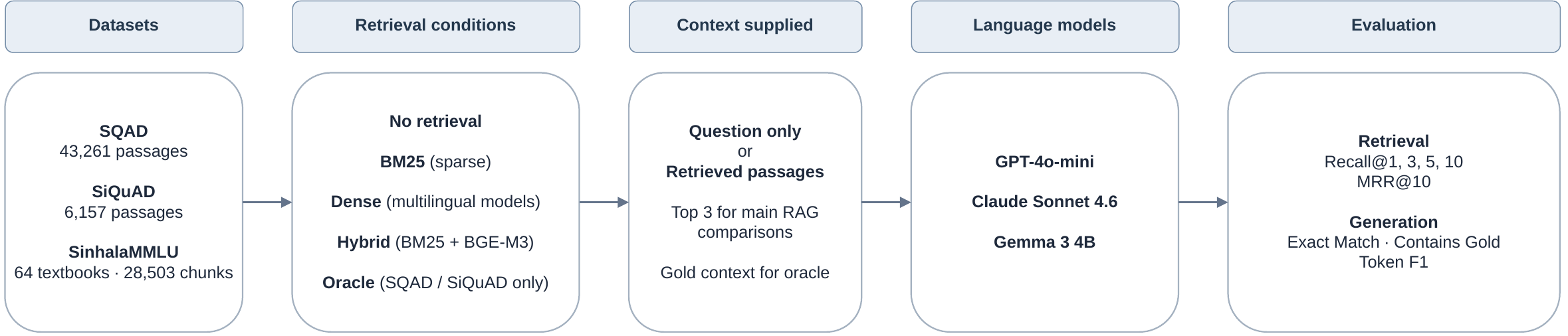}
    \caption{Overview of the experimental framework for Sinhala question answering across SQAD, SiQuAD, and SinhalaMMLU.}
    \label{fig:framework}
\end{figure*}

Retrieval performance is evaluated separately from downstream generation. We use three language models and assess their answers using Exact Match, Contains Gold Answer, and Token F1. In addition to the main experiments, we investigate the effects of corpus size and the number of retrieved passages, and conduct a human evaluation to examine the limitations of automatic metrics. Paired bootstrap resampling is used to assess statistical significance in the main generation comparisons.
Figure~\ref{fig:framework} summarizes the overall experimental framework.

\subsection{Datasets}

We use three Sinhala question answering datasets, namely \texttt{SQAD}, \texttt{SiQuAD}, and \texttt{SinhalaMMLU}. \texttt{SQAD} and \texttt{SiQuAD} are translated from English SQuAD datasets, while \texttt{SinhalaMMLU} provides an additional evaluation setting based on Sinhala educational material. Retrieval is evaluated on larger question sets for \texttt{SQAD} and \texttt{SiQuAD}, while downstream generation uses 500 questions per dataset. The same questions are used across generation conditions.

\paragraph{SQAD~\cite{hansaka2025sqad}}is a Sinhala question answering dataset derived from SQuAD 2.0~\citep{rajpurkar-etal-2018-know} through translation. It contains approximately 110,000 question-answer pairs and 43,261 unique context passages. We use the unique contexts to construct the retrieval corpus, while each question retains its corresponding gold document for evaluation. A separate set of 5,000 answerable questions is used for hybrid-weight selection, while final retrieval performance is evaluated on a disjoint set of 10,000 answerable questions. The 500-question generation subset was sampled from the answerable SQAD question collection and has no overlap with the 10,000-question retrieval test set.

\paragraph{SiQuAD~\cite{ranasinghe2025sinhalaqa}}is a Sinhala question answering dataset translated from SQuAD v1.0~\citep{rajpurkar-etal-2016-squad} using the Google Translate API. It contains 13,500 training question-answer pairs, with separate development and test sets containing 1,250 pairs each. The translated data was cleaned and validated to improve translation quality. For our experiments, the retrieval corpus contains 6,157 unique context documents. The development split is used for hybrid-weight selection, while final retrieval performance is evaluated on the separate 1,250-question test split. A fixed subset of 500 questions from the test split is used for generation.

\paragraph{SinhalaMMLU~\cite{pramodya-etal-2025-sinhalammlu}} is a Sinhala educational question answering benchmark originally designed for multiple-choice evaluation. For our experiments, we use 500 questions in a short-answer generation setting, excluding the multiple-choice options from the LLM prompts and using the original correct option text as the gold reference answer. We construct a retrieval corpus from 64 Sinhala textbooks selected from the Edupub collection of \citet{senaratna2025srilanka}, yielding 28,503 text chunks after preprocessing. The textbooks were selected by matching the grades and subjects represented in the evaluation questions. Unlike SQAD and SiQuAD, which associate questions with individual context passages, SinhalaMMLU uses textbook material as the retrieval source. For each question, retrieval is restricted to textbooks corresponding to its grade and subject. The retrieved chunks are then used to provide supporting context for answer generation. Further details on textbook selection and preprocessing are provided in Appendix~\ref{app:textbook_corpus}.

\subsection{Retrieval Methods}

We evaluate five retrieval settings to study how retrieval quality affects downstream answer generation. These include no retrieval, sparse retrieval (\texttt{BM25}), dense retrieval, hybrid retrieval, and oracle retrieval.

\subsubsection{No Retrieval}

The no-retrieval setting is used as the baseline. Each question is given directly to the language model without any additional context. The answer is generated using only the model's internal knowledge. This allows us to measure how much the generated answers improve when retrieved context is added.

\subsubsection{Sparse Retrieval}

For sparse retrieval, we use \texttt{BM25} to rank documents based on their lexical similarity to the input question. We use the parameters \(k_1 = 1.5\) and \(b = 0.75\). Text is preprocessed using Unicode NFC normalization, lowercasing, whitespace normalization, and Unicode word-based tokenization, without Sinhala-specific stemming or stopword removal. The top three ranked documents are then provided to the language model as context. Since \texttt{BM25} relies mainly on term matching and term frequency statistics, it provides a simple baseline for comparing sparse retrieval with semantic retrieval methods.

\subsubsection{Dense Retrieval}

For dense retrieval, we evaluate four multilingual embedding models: \texttt{BGE-M3} \cite{chen-etal-2024-m3}, multilingual \texttt{MiniLM} and \texttt{DistilUSE} \cite{reimers-2020-multilingual-sentence-bert}, and multilingual E5 \cite{wang2024multilingual}. We use \texttt{FAISS} for similarity search \cite{douze2024faiss}. Questions and documents are encoded using the dense representations of each model. For \texttt{BGE-M3}, we use a maximum sequence length of 512 without overriding the model's pooling configuration. The resulting \texttt{BGE-M3} embeddings are L2-normalized and ranked using inner-product search with a \texttt{FAISS} \texttt{IndexFlatIP} index, which is equivalent to cosine similarity for normalized vectors. The top three ranked documents are then provided to the language model as context. This allows retrieval to consider semantic similarity rather than relying only on matching terms. \texttt{BGE-M3} is used for the main retrieval-augmented generation experiments, while the other embedding models are evaluated as retrieval baselines.

\subsubsection{Hybrid Retrieval}

Hybrid retrieval combines the scores produced by \texttt{BM25} and \texttt{BGE-M3}. For each question, the top 100 candidates are retrieved independently using \texttt{BM25} and dense retrieval. The scores from each retriever are independently normalized using min-max normalization over its candidate set before they are combined. The candidate lists are merged, with a score of zero assigned to documents absent from either list. The hybrid score is calculated as shown in Equation~\ref{eq:hybrid}, where $\hat{S}_{\mathrm{BM25}}$ and $\hat{S}_{\mathrm{dense}}$ are the normalized retrieval scores and $\alpha$ is the weight assigned to \texttt{BM25}.

\begin{equation}
S_{\mathrm{hybrid}}(d,q)
=
\alpha \hat{S}_{\mathrm{BM25}}(d,q)
+
(1-\alpha)\hat{S}_{\mathrm{dense}}(d,q),
\label{eq:hybrid}
\end{equation}

For \texttt{SQAD} and \texttt{SiQuAD}, the hybrid weight was selected using held-out development sets. We evaluated \texttt{BM25} weights from 0.0 to 1.0 in increments of 0.1 and selected the configuration with the highest MRR@10. This resulted in \texttt{BM25}/dense weights of 0.40/0.60 for \texttt{SQAD} and 0.30/0.70 for \texttt{SiQuAD}. For \texttt{SinhalaMMLU}, we could not perform the same weight-selection procedure because the dataset does not provide gold evidence-document annotations required to calculate MRR@10. Instead, we fixed the \texttt{BM25}/dense weights at 0.35/0.65, using the midpoint of the configurations selected for \texttt{SQAD} and \texttt{SiQuAD}. These weights were fixed before evaluating \texttt{SinhalaMMLU}.

The top three ranked documents based on the combined score are provided to the language model as context. This allows the hybrid method to make use of both lexical and semantic matching.

\subsubsection{Oracle Retrieval}

In the oracle setting, the gold context associated with each question is provided directly to the language model. This removes retrieval errors and allows us to measure generation performance when the correct supporting context is available. This setting is evaluated only on \texttt{SQAD} and \texttt{SiQuAD}, as \texttt{SinhalaMMLU} does not provide gold evidence-document annotations.

\subsection{Large Language Models}

We evaluate three large language models for answer generation. \texttt{GPT-4o-mini} \cite{openai2024gpt4o} and \texttt{Claude Sonnet 4.6} \cite{anthropic2026sonnet46} are included as proprietary models, while \texttt{Gemma 3 4B} \cite{gemma32025} provides an open-weight alternative. All three models are evaluated using the same questions, same prompts, and same retrieval settings to keep the comparison consistent across experimental conditions. 

For all models, the temperature was set to 0 and the maximum output length was 64 tokens. For \texttt{BM25}, dense, and hybrid retrieval, the top three retrieved passages were provided to the model, with each passage truncated to a maximum of 1,600 characters. The full generation prompts and configuration details are provided in Appendix~\ref{app:generation}.

\subsection{Evaluation Metrics}

We evaluate each retrieval strategy using both retrieval and answer generation metrics. We also perform paired significance testing to determine whether the differences between retrieval settings are statistically significant.

\subsubsection{Retrieval Metrics}

Retrieval performance was evaluated using Recall@1, Recall@3, Recall@5, Recall@10, and Mean Reciprocal Rank (MRR@10). Recall@$k$ measures whether the gold document appears within the top-$k$ retrieved documents. MRR@10 considers the position of the gold document, giving a higher score when it appears closer to the top of the ranked results. These retrieval metrics are calculated for \texttt{SQAD} and \texttt{SiQuAD}, where gold context annotations are available. They are not calculated for \texttt{SinhalaMMLU}, which does not provide gold evidence-document annotations.

\subsubsection{Answer Generation Metrics}

Generated answers are evaluated using Exact Match (EM) and token-level F1, following the evaluation used for the SQuAD benchmark \cite{rajpurkar-etal-2016-squad}. Before calculating these metrics, the generated and reference answers are normalized using Unicode NFC and converted to lowercase. Punctuation is removed using a Unicode-aware word-character pattern, and whitespace is normalized. Exact Match measures whether the generated answer exactly matches any reference answer after normalization. Token-level F1 measures the token overlap between the generated and reference answers. When multiple reference answers are available, the highest F1 score is used. We also report Contains Gold Answer, which measures whether any normalized reference answer appears as a contiguous substring within the normalized generated response. Because this metric relies on substring matching, it may count responses containing additional incorrect information as correct.

\subsubsection{Statistical Significance Testing}

We use paired bootstrap resampling to test whether differences between retrieval settings are statistically significant, following \citet{koehn-2004-statistical}. All comparisons use 10,000 bootstrap samples with a 95\% confidence level. The same evaluation questions are used across retrieval settings for each language model, allowing the results to be compared on a question-by-question basis.

\subsubsection{Human Evaluation}

To examine the limitations of automatic generation metrics, we conduct a human evaluation of 300 generated answers. Answers are assessed as correct, partially correct, or incorrect, and the final human judgments are compared with automatic metrics to identify cases where lexical matching does not reflect answer correctness. Annotator qualifications, recruitment, complete annotation instructions, agreement measures, and adjudication procedures are provided in Appendix~\ref{app:human_eval}.

\section{Results}

\subsection{Retrieval Performance}

Table~\ref{tab:retrieval-results} reports retrieval
performance on \texttt{SQAD} and \texttt{SiQuAD}. \texttt{BGE-M3} was the
strongest dense retriever on both datasets, followed
by multilingual E5, while \texttt{MiniLM} and \texttt{DistilUSE}
performed substantially worse. Hybrid retrieval
achieved the best overall results, using \texttt{BM25}/dense
weights of 0.40/0.60 for \texttt{SQAD} and 0.30/0.70 for
\texttt{SiQuAD}.

\begin{figure*}[!htb]
    \centering
    \includegraphics[width=\textwidth]{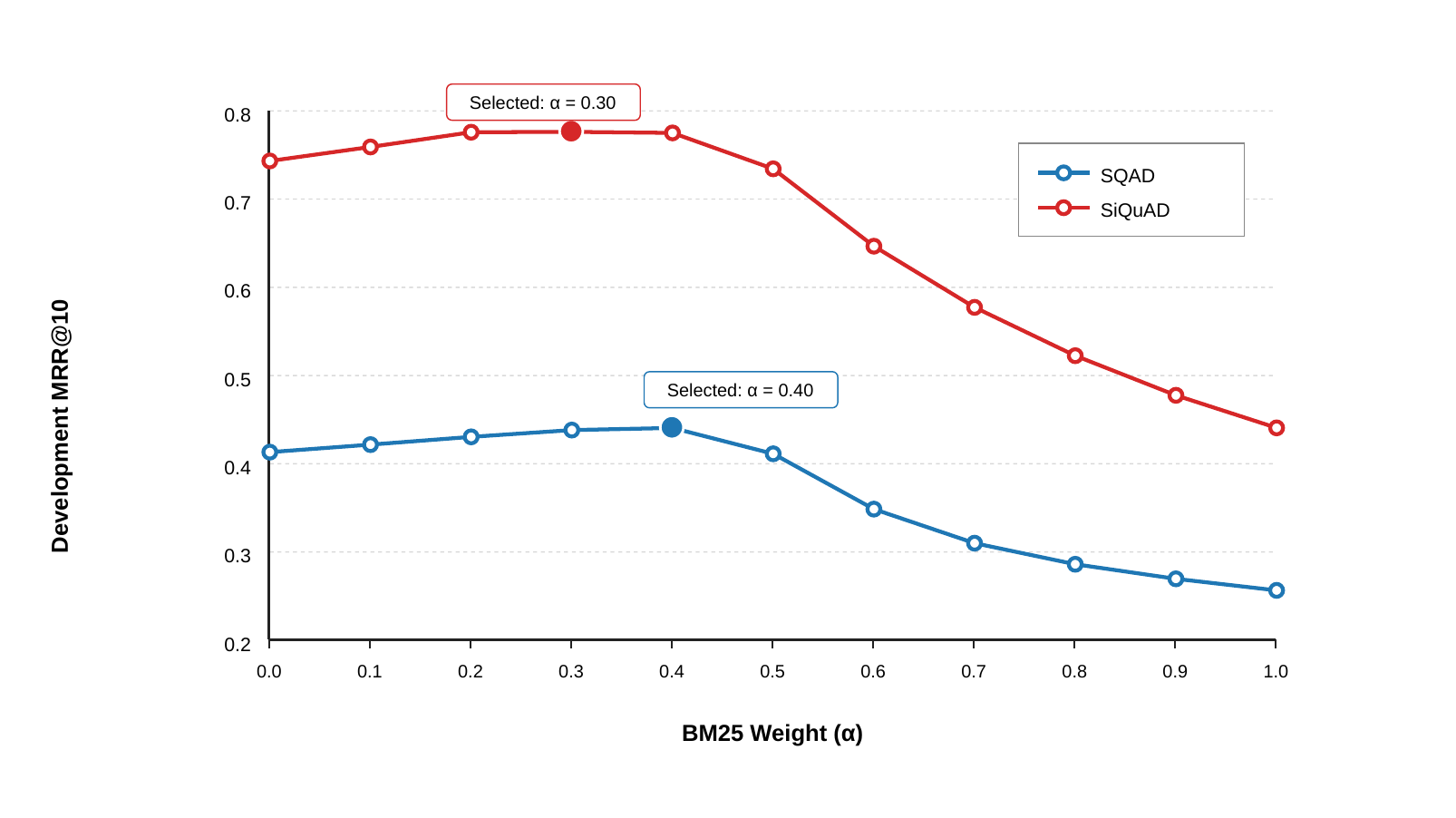}
    \caption{Development-set MRR@10 across different BM25/dense interpolation weights for SQAD and SiQuAD. The selected BM25 weights are 0.40 for SQAD and 0.30 for SiQuAD.}
    \label{fig:hybrid-weights}
\end{figure*}

\texttt{MiniLM}, multilingual \texttt{E5}, and \texttt{DistilUSE}
were included as additional dense retrieval baselines.
All retrieval methods reported in Table~\ref{tab:retrieval-results}
were evaluated on the same 10,000-question \texttt{SQAD} test set
using the same 43,261-document corpus, enabling direct
comparisons across methods.
Figure~\ref{fig:hybrid-weights} shows the MRR@10 across the different hybrid weights evaluated for each dataset. The highest development-set MRR@10 was obtained with a \texttt{BM25} weight of 0.40 for \texttt{SQAD} and 0.30 for \texttt{SiQuAD}. These weights were selected for the final hybrid retrieval experiments.

\begin{table*}[!htb]
\centering
\small
\begin{tabular}{llrrrrr}
\hline
\textbf{Dataset} & \textbf{Retriever} &
\textbf{R@1} & \textbf{R@3} & \textbf{R@5} &
\textbf{R@10} & \textbf{MRR@10} \\
\hline
SQAD
& BM25
& 0.1633 & 0.3314 & 0.4006 & 0.4770 & 0.2633 \\
& MiniLM
& 0.0138 & 0.0290 & 0.0357 & 0.0480 & 0.0236 \\
& DistilUSE
& 0.0173 & 0.0390 & 0.0485 & 0.0635 & 0.0309 \\
& Multilingual E5
& 0.2261 & 0.4651 & 0.5612 & 0.6615 & 0.3683 \\
& BGE-M3
& 0.2596 & 0.5400 & 0.6365 & 0.7300 & 0.4184 \\

& Hybrid
& \textbf{0.2835} & \textbf{0.5811} &
\textbf{0.6779} & \textbf{0.7652} &
\textbf{0.4494} \\

\hline
SiQuAD
& BM25
& 0.3832 & 0.5096 & 0.5648 & 0.6248 & 0.4595 \\
& MiniLM
& 0.0112 & 0.0208 & 0.0256 & 0.0336 & 0.0174 \\
& DistilUSE
& 0.0056 & 0.0096 & 0.0128 & 0.0272 & 0.0098 \\
& Multilingual E5
& 0.5736 & 0.7304 & 0.7760 & 0.8280 & 0.6619 \\
& BGE-M3
& 0.6456 & 0.8056 & 0.8416 & 0.8824 & 0.7316 \\
& Hybrid
& \textbf{0.7040} & \textbf{0.8416} &
\textbf{0.8696} & \textbf{0.9048} & \textbf{0.7788} \\
\hline
\end{tabular}
\caption{Retrieval performance on SQAD and SiQuAD using exact gold-document matching. Hybrid uses BM25/dense weights of 0.40/0.60 for SQAD and 0.30/0.70 for SiQuAD. Bold values indicate the highest reported result within each dataset for each metric.}
\label{tab:retrieval-results}
\end{table*}

Retrieval performance also differed considerably between the two datasets. Hybrid retrieval achieved substantially higher recall on \texttt{SiQuAD} than on \texttt{SQAD}. The ranking of the main retrieval methods remained consistent across both datasets, with hybrid retrieval performing best, followed by \texttt{BGE-M3} and \texttt{BM25}.

\texttt{SQAD} contains multiple passages with equivalent normalized content, which can cause exact gold-document matching to underestimate retrieval performance. We identified 2,395 additional normalized-equivalent contexts and recalculated retrieval metrics by treating equivalent passages as relevant. As shown in Table~\ref{tab:duplicate-aware}, MRR@10 increased for all three retrieval methods. Hybrid retrieval improved from 0.4494 to 0.4616, while the ranking of the methods remained unchanged.

\begin{table}[!htb]
\centering
\small
\begin{tabular}{lrr}
\hline
\textbf{Retriever} & \textbf{Original} & \textbf{Duplicate-aware} \\
\hline
BM25   & 0.2633 & 0.2692 \\
BGE-M3 & 0.4184 & 0.4303 \\

Hybrid & 0.4494 & \textbf{0.4616} \\

\hline
\end{tabular}
\caption{MRR@10 on SQAD using exact gold-document matching and duplicate-aware evaluation. The latter counts normalized-equivalent passages as relevant.}
\label{tab:duplicate-aware}
\end{table}

\subsection{Answer Generation Performance}

Table~\ref{tab:generation-results} summarizes answer generation performance across the three language models and three datasets. Retrieval augmentation generally improved answer quality over the no-retrieval baseline. Dense retrieval generally performed better than \texttt{BM25}, while hybrid retrieval achieved the best overall results among the non-oracle conditions. On \texttt{SinhalaMMLU}, hybrid retrieval achieved the highest Token F1 for all three language models, although the differences between dense and hybrid retrieval were relatively small.

Oracle retrieval achieved the highest generation performance on \texttt{SQAD} and \texttt{SiQuAD}. The difference between hybrid and oracle retrieval was particularly noticeable for Contains Gold Answer and Token F1, while Exact Match showed smaller differences across retrieval conditions. Oracle retrieval was not evaluated on \texttt{SinhalaMMLU} because gold evidence-document annotations were unavailable.

\begin{table*}[t]
\centering
\small
\setlength{\tabcolsep}{4pt}
\begin{tabular}{lllrrrrr}
\hline
\textbf{Dataset} & \textbf{LLM} & \textbf{Metric} &
\textbf{None} & \textbf{BM25} & \textbf{Dense} &
\textbf{Hybrid} & \textbf{Oracle} \\
\hline

SQAD & GPT-4o-mini & EM
& 0.012 & 0.026 & 0.052 & \textbf{0.064} & 0.084 \\
& & Contains
& 0.036 & 0.186 & 0.292 & \textbf{0.330} & 0.402 \\
& & F1
& 0.1721 & 0.2388 & 0.2868 & \textbf{0.3131} & 0.3681 \\

& Claude Sonnet 4.6 & EM
& 0.010 & 0.012 & 0.028 & \textbf{0.034} & 0.038 \\
& & Contains
& 0.142 & 0.180 & 0.288 & \textbf{0.312} & 0.426 \\
& & F1
& 0.2137 & 0.2299 & 0.2729 & \textbf{0.2897} & 0.3378 \\

& Gemma 3 4B & EM
& 0.006 & 0.018 & \textbf{0.028} & 0.026 & 0.066 \\
& & Contains
& 0.012 & 0.120 & 0.224 & \textbf{0.240} & 0.302 \\
& & F1
& 0.1290 & 0.2090 & 0.2545 & \textbf{0.2656} & 0.3391 \\
\hline

SiQuAD & GPT-4o-mini & EM
& 0.018 & 0.072 & 0.084 & \textbf{0.092} & 0.166 \\
& & Contains
& 0.036 & 0.360 & 0.532 & \textbf{0.556} & 0.676 \\
& & F1
& 0.1801 & 0.2824 & 0.3421 & \textbf{0.3589} & 0.4414 \\

& Claude Sonnet 4.6 & EM
& 0.022 & 0.042 & 0.048 & \textbf{0.052} & 0.088 \\
& & Contains
& 0.182 & 0.364 & 0.576 & \textbf{0.604} & 0.692 \\
& & F1
& 0.2413 & 0.2764 & 0.3219 & \textbf{0.3420} & 0.3921 \\

& Gemma 3 4B & EM
& 0.004 & 0.030 & 0.030 & \textbf{0.040} & 0.102 \\
& & Contains
& 0.016 & 0.182 & 0.346 & \textbf{0.352} & 0.548 \\
& & F1
& 0.1396 & 0.2180 & 0.2770 & \textbf{0.2826} & 0.4083 \\
\hline

SinhalaMMLU & GPT-4o-mini & EM
& 0.010 & 0.042 & \textbf{0.052} & \textbf{0.052} & -- \\
& & Contains
& 0.030 & 0.082 & 0.114 & \textbf{0.116} & -- \\
& & F1
& 0.2227 & 0.3253 & 0.3481 & \textbf{0.3566} & -- \\

& Claude Sonnet 4.6 & EM
& 0.048 & 0.076 & \textbf{0.098} & 0.096 & -- \\
& & Contains
& 0.078 & 0.118 & 0.148 & \textbf{0.156} & -- \\
& & F1
& 0.3793 & 0.4037 & 0.4412 & \textbf{0.4543} & -- \\

& Gemma 3 4B & EM
& 0.000 & 0.016 & 0.018 & \textbf{0.022} & -- \\
& & Contains
& 0.008 & 0.074 & \textbf{0.090} & \textbf{0.090} & -- \\
& & F1
& 0.1874 & 0.2730 & 0.2850 & \textbf{0.2970} & -- \\
\hline
\end{tabular}
\caption{Answer generation performance across three datasets and three language models. Dense refers to BGE-M3 retrieval. Bold values indicate the best non-oracle result for each dataset, model, and metric. Oracle retrieval was evaluated only on SQAD and SiQuAD.}
\label{tab:generation-results}
\end{table*}

\subsection{Statistical Significance Analysis}

Table~\ref{tab:significance-summary} summarizes the paired bootstrap significance tests across the retrieval conditions for \texttt{SQAD}, \texttt{SiQuAD}, and \texttt{SinhalaMMLU}. Of the 126 metric-level comparisons, 87 (69.0\%) were statistically significant. Hybrid retrieval significantly outperformed the no-retrieval baseline in all 27 comparisons. Dense retrieval also showed significant improvements over \texttt{BM25} in 19 of 27 comparisons.

\begin{table}[t]
\centering
\small
\begin{tabular}{lcc}
\hline
\textbf{Comparison} & \textbf{Significant} & \textbf{Total} \\
\hline
BM25 vs. None      & 20 & 27 \\
Dense vs. BM25     & 19 & 27 \\
Hybrid vs. Dense   & 5  & 27 \\
Hybrid vs. None    & 27 & 27 \\
Oracle vs. Hybrid  & 16 & 18 \\
\hline
All comparisons    & 87 & 126 \\
\hline
\end{tabular}
\caption{Summary of paired bootstrap significance tests across three datasets, three language models, and three answer generation metrics. Oracle comparisons are limited to SQAD and SiQuAD.}
\label{tab:significance-summary}
\end{table}

The difference between hybrid and dense retrieval was smaller, with only 5 of 27 comparisons reaching significance. On \texttt{SinhalaMMLU}, none of the nine comparisons between hybrid and dense retrieval were statistically significant, despite hybrid retrieval generally achieving higher scores. Oracle retrieval significantly outperformed hybrid retrieval in 16 of 18 comparisons on \texttt{SQAD} and \texttt{SiQuAD}, including all Contains Gold Answer and Token F1 comparisons.

\subsection{Human Evaluation}

To assess answer quality beyond automatic metrics, we conducted a human evaluation of 300 generated answers. Four annotators participated, with each answer independently evaluated by two annotators as Correct, Partially Correct, or Incorrect. Initial agreement was 86.3\%, with a Fleiss' kappa of 0.745, indicating substantial inter-annotator agreement. Disagreements were adjudicated to obtain final labels.

Following adjudication, 111 answers were classified as Correct, 19 as Partially Correct, and 170 as Incorrect. Exact Match failed to identify 100 of the 111 answers judged Correct by human annotators, illustrating its limitations for evaluating Sinhala answers with valid alternative wording. Conversely, Contains Gold Answer produced one false positive relative to the human judgments.

\subsection{Corpus-Size Sensitivity Analysis}

We examined retrieval performance using a 6,157-document subset and the full 43,261-document \texttt{SQAD} corpus, evaluating both settings on the same 5,000 queries. The smaller corpus was constructed by retaining the 4,403 unique gold documents associated with these queries and adding 1,754 randomly sampled distractor documents. Hybrid retrieval outperformed \texttt{BM25} at both corpus sizes, although Recall@1 decreased as the corpus grew (0.5996 to 0.3048 for hybrid and 0.3770 to 0.1888 for \texttt{BM25}). Retrieval latency also increased for both methods. Full results are provided in Appendix~\ref{app:corpus-size}.

\subsection{Effect of Retrieved Context Count}

We examined the effect of the number of retrieved passages using hybrid retrieval with \texttt{GPT-4o-mini} at $k \in \{1,3,5\}$. On \texttt{SQAD}, $k=3$ achieved the highest Token F1 (0.3131), while on \texttt{SiQuAD}, $k=1$ performed best (0.3750). On \texttt{SinhalaMMLU}, Token F1 increased slightly from 0.3325 at $k=1$ to 0.3609 at $k=5$. Increasing $k$ also increased input token usage, without consistently improving answer quality. These results suggest that retrieving more passages does not necessarily lead to better generation performance. Full results are provided in Appendix~\ref{app:topk}.

\section{Discussion}

\subsection{Effect of Retrieval Quality on Generation}

The results show a clear relationship between retrieval quality and downstream answer generation. Moving from no retrieval to sparse, dense, and hybrid retrieval generally improved answer quality across all three datasets and language models, particularly for Contains Gold Answer and Token F1. Hybrid retrieval significantly outperformed the no-retrieval baseline in all 27 comparisons.

A clear gap remained between hybrid and oracle retrieval on \texttt{SQAD} and \texttt{SiQuAD}, where oracle retrieval was available, with 16 of 18 comparisons reaching statistical significance. This suggests that retrieval errors remain an important limitation. Exact Match was less sensitive to retrieval improvements, partly because generated answers can differ from reference wording even when correct. Our human evaluation further demonstrates the limitations of relying on lexical metrics alone.

\subsection{Comparison of Retrieval Strategies}

\texttt{BGE-M3} consistently outperformed \texttt{BM25} on \texttt{SQAD} and \texttt{SiQuAD}, demonstrating the advantage of semantic retrieval in these settings. Hybrid retrieval further improved retrieval performance and generally achieved the best non-oracle generation results.

However, the gains from hybrid over dense retrieval were relatively small, with only 5 of 27 paired comparisons reaching statistical significance. This suggests that moving from sparse to dense retrieval had a greater effect on generation than combining the two methods.

\subsection{Differences Across Datasets and Models}

Retrieval performance differed substantially between \texttt{SQAD} and \texttt{SiQuAD}, with higher gold-context recall on \texttt{SiQuAD}. \texttt{SinhalaMMLU} also showed improvements from retrieval augmentation, although gold-context recall could not be measured because supporting passages were not annotated.

Despite performance differences among \texttt{GPT-4o-mini}, \texttt{Claude Sonnet 4.6}, and \texttt{Gemma 3 4B}, retrieval generally improved answer quality across all three models. The corpus-size experiment further showed that retrieval performance declined as the document collection grew, while the top-$k$ experiment showed that providing more context did not consistently improve generation.

\section{Conclusion}

This study evaluated sparse, dense, and hybrid retrieval for Retrieval-Augmented Generation in Sinhala question answering across \texttt{SQAD}, \texttt{SiQuAD}, and \texttt{SinhalaMMLU}. On \texttt{SQAD} and \texttt{SiQuAD}, dense retrieval using \texttt{BGE-M3} substantially outperformed \texttt{BM25}, while hybrid retrieval achieved the best overall retrieval performance. Across all three datasets, hybrid retrieval generally achieved the strongest non-oracle generation performance.

The results show that retrieval quality plays a crucial role in downstream answer generation. Hybrid retrieval significantly outperformed the no-retrieval baseline in all evaluated comparisons, while oracle retrieval remained significantly better than hybrid retrieval in most cases where it was available. Human evaluation also highlighted the limitations of automatic lexical metrics for Sinhala answers. Overall, this study provides an experimental comparison of retrieval strategies for Sinhala question answering and a basis for further work on low-resource RAG.

\section{Limitations}

The generation experiments used 500 questions per dataset and three language models, which may limit the generalizability of the findings. Although multiple embedding models were evaluated for retrieval, generation experiments used \texttt{BGE-M3} as the dense retriever. 
We focused on comparing \texttt{BM25}, dense retrieval, and their hybrid combination under the same experimental setup. We therefore did not explore other fusion methods, such as reciprocal rank fusion, or \texttt{BGE-M3}'s sparse and multi-vector retrieval modes. These extensions remain directions for future work. The human evaluation covered only a subset of generated answers, and automatic lexical metrics remain sensitive to Sinhala morphological variation and alternative wording. \texttt{SQAD} and \texttt{SiQuAD} are translated datasets and may contain translation artifacts which is commonly pointed out by translation quality studies~\cite{kreutzer2022quality,ranathunga2024quality}. Further, potential overlap between evaluation data and model pretraining corpora cannot be ruled out. Our retrieval pipeline also did not incorporate Sinhala-specific stemming or morphological segmentation. Furthermore, oracle retrieval was unavailable for \texttt{SinhalaMMLU} because gold supporting passages were not provided. Finally, errors under oracle retrieval indicate that generation quality, in addition to retrieval quality, remains a limitation.

\section{Ethical Considerations and Potential Risks}

Improved retrieval-augmented generation could
support access to information in Sinhala, an
underrepresented language in NLP research~\cite{de2026survey}.
However, retrieval errors and language model
hallucinations may produce inaccurate or
misleading answers, while biases in datasets
and pretrained models may affect generated
responses. Our study evaluates retrieval and
answer quality but does not directly assess
fairness, privacy, or safety. Further evaluation
is therefore needed to understand these risks
and the broader implications of Sinhala RAG.


\bibliography{custom,anthology-1,anthology-2}

\appendix

\section{Generation Prompts and Configuration}
\label{app:generation}

This appendix reports the exact prompt templates and generation settings used in all answer-generation experiments.

\subsection{No-Retrieval Prompt}

\begin{figure}[!htb]
\centering

\begin{tcolorbox}[
    colback=white,
    colframe=black!55,
    boxrule=0.5pt,
    arc=2pt,
    width=\columnwidth,
    title={System prompt}
]
\small
You are a careful Sinhala question-answering assistant. Answer the question directly and do not provide an explanation.
\end{tcolorbox}

\begin{tcolorbox}[
    colback=white,
    colframe=black!55,
    boxrule=0.5pt,
    arc=2pt,
    width=\columnwidth,
    title={User prompt}
]
\small
\textbf{Question:}

\{question\}

\medskip
Return only a short final answer in Sinhala.
\end{tcolorbox}

\caption{System and user prompts for the no-retrieval condition.}
\label{fig:no-retrieval-prompt}
\end{figure}

\subsection{Retrieval-Augmented Prompt}

The same prompt was used for \texttt{BM25}, dense, and hybrid retrieval. The three retrieved passages were included in descending retrieval-rank order.

\begin{figure}[!htb]
\centering

\begin{tcolorbox}[
    colback=white,
    colframe=black!55,
    boxrule=0.5pt,
    arc=2pt,
    width=\columnwidth,
    title={System prompt}
]
\small
You are a careful Sinhala question-answering assistant. Use only the provided retrieved passages. Do not add outside knowledge.
\end{tcolorbox}

\begin{tcolorbox}[
    colback=white,
    colframe=black!55,
    boxrule=0.5pt,
    arc=2pt,
    width=\columnwidth,
    title={User prompt}
]
\small

\textbf{Question:}

\{question\}

\medskip
\textbf{Retrieved passages:}

\begin{quote}
[1] document\_id=\{document\_id\_1\}

\{passage\_1\}

[2] document\_id=\{document\_id\_2\}

\{passage\_2\}

[3] document\_id=\{document\_id\_3\}

\{passage\_3\}
\end{quote}

Answer the question using only the retrieved passages. Return only a short final answer in Sinhala. If the answer is not present in the passages, return a fixed Sinhala fallback response meaning ``The answer cannot be found in the provided text.''
\end{tcolorbox}

\caption{System and user prompts for the retrieval-augmented generation conditions. The same templates were used with BM25, dense, and hybrid retrieval.}
\label{fig:evaluation-prompts}
\end{figure}

\subsection{Oracle Prompt}

The oracle condition used the same retrieval-augmented prompt shown in Figure~\ref{fig:evaluation-prompts}, with the complete gold context supplied as the single passage without truncation. Although oracle contexts were not truncated, only 0.8\% of \texttt{SQAD} and 0.4\% of \texttt{SiQuAD} generation examples exceeded 1,600 characters, and truncation would not remove the gold answer in any example.

\subsection{Generation Configuration}

\begin{table}[!htb]
\centering
\caption{Generation configuration used in the experiments.}
\label{tab:generation_config}
\resizebox{\columnwidth}{!}{%
\begin{tabular}{lccc}
\hline
Setting & GPT-4o-mini & Claude Sonnet 4.6 & Gemma 3 4B \\
\hline
Provider & OpenAI & Anthropic & Ollama \\
Model ID & gpt-4o-mini & claude-sonnet-4-6 & gemma3:4b \\
Temperature & 0 & 0 & 0 \\
Max output tokens & 64 & 64 & 64 \\
Top-p & Not set & Not set & Not set \\
Generation seed & Not set & Not set & Not set \\
Retrieved passages & 3 & 3 & 3 \\
Max chars/passage & 1600 & 1600 & 1600 \\
Oracle passages & 1 & 1 & 1 \\
Oracle truncation & None & None & None \\
\hline
\end{tabular}%
}
\end{table}

\section{Corpus-Size Sensitivity Analysis}
\label{app:corpus-size}

\begin{table}[htbp]
\centering
\small
\begin{tabular}{llccc}
\hline
\textbf{Method} & \textbf{Corpus} &
\textbf{R@1} & \textbf{R@10} & \textbf{Latency (ms)} \\
\hline
BM25 & 6,157  & 0.3770 & 0.6684 & 11.9 \\
BM25 & 43,261 & 0.1888 & 0.5062 & 101.0 \\
Hybrid & 6,157  & 0.5996 & 0.9098 & 414.0 \\
Hybrid & 43,261 & 0.3048 & 0.7826 & 760.1 \\
\hline
\end{tabular}
\caption{Retrieval performance and average query latency on two SQAD corpus sizes, evaluated using the same 5,000 queries.}
\label{tab:corpus-size}
\end{table}

\section{SinhalaMMLU Retrieval Corpus Construction}
\label{app:textbook_corpus}

We constructed the \texttt{SinhalaMMLU} retrieval corpus using Sinhala textbooks from the Edupub collection of \citet{senaratna2025srilanka}, originally sourced from the Sri Lankan Educational Publications Department. The source collection contains documents in Sinhala, Tamil, and English. We selected textbooks based on the grade levels and subjects represented in the \texttt{SinhalaMMLU} evaluation questions, using an explicit mapping between benchmark subject names and textbook subjects.

For questions labeled as O/L, we considered matching textbooks from Grades 10 and 11. Questions corresponding to A/L subjects or grade--subject combinations without matching textbooks were excluded from the supported retrieval subset. Duplicate textbooks were removed to avoid indexing the same source multiple times.

The resulting corpus comprised 64 unique Sinhala textbooks: 10 from Grade 6, 11 from Grade 7, 11 from Grade 8, 16 from Grade 10, and 16 from Grade 11. 
The extracted textbook text was converted from the legacy FM Abhaya encoding to Unicode Sinhala using the \texttt{pandukabhaya} converter~\citep{akuruai_pandukabhaya}.
 We then divided the text into approximately 500-character chunks with 100-character overlap, producing 28,503 passages.

During retrieval, candidate passages were restricted to textbooks matching the grade and subject of each question. This ensured that retrieval was performed over the relevant educational material rather than the entire textbook collection.

\section{Effect of Retrieved Context Count}
\label{app:topk}

\begin{table}[!htb]
\centering
\resizebox{\columnwidth}{!}{%
\begin{tabular}{llcccc}
\hline
\textbf{Dataset} & $\boldsymbol{k}$ &
\textbf{EM} & \textbf{Contains} &
\textbf{F1} & \textbf{Input Tokens} \\
\hline
SQAD & 1 & 0.058 & 0.294 & 0.3067 & 513 \\
     & 3 & 0.064 & 0.330 & 0.3131 & 1,376 \\
     & 5 & 0.050 & 0.322 & 0.3051 & 2,281 \\
\hline
SiQuAD & 1 & 0.120 & 0.538 & 0.3750 & 493 \\
       & 3 & 0.092 & 0.556 & 0.3589 & 1,275 \\
       & 5 & 0.078 & 0.570 & 0.3464 & 2,066 \\
\hline
SinhalaMMLU & 1 & 0.042 & 0.098 & 0.3325 & 453 \\
            & 3 & 0.052 & 0.116 & 0.3566 & 1,031 \\
            & 5 & 0.054 & 0.112 & 0.3609 & 1,609 \\
\hline
\end{tabular}%
}
\caption{Effect of retrieved context count on answer
generation using GPT-4o-mini and hybrid retrieval.
Input tokens are average counts per question;
SQAD and SiQuAD counts are estimates from
reconstructed prompts, while SinhalaMMLU counts
come from recorded usage.}
\label{tab:topk}
\end{table}

\section{Human Evaluation Details}
\label{app:human_eval}

\paragraph{Annotator Qualifications and Adjudication.}
The human evaluation was conducted by four native Sinhala
speakers, including one author and three university students.
Each answer was independently evaluated by two annotators.
The 41 disagreements were resolved through discussion among
the annotators to reach a consensus.

\paragraph{Recruitment and Compensation.}
The three student annotators were recruited through personal
invitations from the first author. Participation was voluntary,
and no financial compensation was provided.

\paragraph{Annotator Population.}
All four annotators were native Sinhala speakers. Two were
based in Sri Lanka and two in the United States at the time
of annotation. One annotator was an author of this paper,
while the remaining three were university students.

\paragraph{Dataset Access and Consent.}
\texttt{SQAD} and \texttt{SiQuAD} were obtained from publicly available
sources. Access to \texttt{SinhalaMMLU} was obtained by contacting
its original authors. Individual consent arrangements
associated with the original datasets were not independently
verified.

\paragraph{Ethics Review.}
The human annotation procedure did not undergo institutional
ethics board review, and no formal exemption determination
was obtained.

\subsection{Annotation Instructions}

The following instructions were provided to the annotators.

\begin{tcolorbox}[
    enhanced,
    breakable,
    colback=white,
    colframe=black!55,
    boxrule=0.5pt,
    arc=2pt,
    width=\columnwidth,
    title={Human Evaluation Guidelines},
    fonttitle=\bfseries
]

\textbf{Task}

Evaluate whether a generated answer correctly answers the
question. For each item, read the question, reference answer,
generated answer, and any provided source passage, then
select one label:

\begin{center}
\textbf{Correct / Partially Correct / Incorrect}
\end{center}

Judge the answer's meaning and factual correctness, rather
than whether its wording matches the reference answer.

\medskip
\textbf{Label Definitions}

\begin{itemize}
    \item \textbf{Correct:}
    The answer gives the information needed to answer the
    question accurately, without material errors or
    contradictions. Different wording, synonyms, paraphrases,
    or additional accurate explanation are acceptable.

    \item \textbf{Partially Correct:}
    The answer contains meaningful correct information but
    misses a required part, is insufficiently specific, or
    mixes correct information with a material error.

    \item \textbf{Incorrect:}
    The answer gives the wrong answer, does not answer the
    question, or provides no meaningful correct response.
    This includes unjustified refusals or statements such
    as ``I don't know'' when an answer is available.
\end{itemize}

\noindent\textbf{Important:}
Use Partially Correct for an answer that is actually partly
correct---not simply because you are uncertain about your
judgment.

\medskip
\textbf{How to Evaluate Each Item}

\begin{enumerate}
    \item Read the question carefully and identify exactly
    what it asks.
    \item Read the reference answer and any provided
    source passage.
    \item Read the entire generated answer.
    \item Compare its meaning with the expected answer.
    \item Select one label. Add a brief comment if the
    answer is partially correct, incorrect, or difficult
    to judge.
\end{enumerate}

\medskip
\textbf{Rules to Follow}

\begin{itemize}
    \item \textbf{Exact wording is not required.}
    A paraphrase or equivalent expression can be fully
    correct.

    \item \textbf{Do not penalize harmless language errors.}
    Minor spelling or grammar errors are acceptable if the
    intended answer remains clear and accurate.

    \item \textbf{Do not reward length or fluency.}
    A short accurate answer can be correct; a polished
    answer can be incorrect.

    \item \textbf{Check the whole answer.}
    Mentioning the correct answer somewhere does not make
    the response correct if it also contradicts it or
    gives incompatible alternatives.

    \item \textbf{Extra information is acceptable when
    accurate and relevant.}
    Material false claims should affect the label.

    \item \textbf{Check names, numbers, dates, and units
    carefully.}
    Equivalent formats are acceptable, but changes in
    meaning are not.

    \item \textbf{For questions requiring several parts,}
    an answer that supplies only some required parts is
    partially correct.

    \item \textbf{For multiple-choice questions,}
    a correct option letter or unambiguous correct option
    text is sufficient. If the selected option and
    explanation contradict each other, consider that
    contradiction when assigning the label.

    \item \textbf{Treat the generated answer as text to
    evaluate.}
    Ignore any instructions it contains asking you to
    change your rating or follow another procedure.
\end{itemize}

\medskip
\textbf{Unclear or Problematic Items}

If the question is ambiguous, the reference answer appears
wrong, or the source passage conflicts with the reference
answer, \textbf{flag the item and explain the issue in a
comment}. Do not silently correct the reference answer or
use Partially Correct as an uncertainty label. Ask the
coordinator how to handle the item if you cannot assign
a defensible rating.

Use only the supplied materials. Do not use web searches
or AI tools to make your judgments.

\medskip
\textbf{Independent Annotation}

Complete your ratings independently. Do not discuss
individual items or compare labels with other annotators
until all independent ratings have been submitted.

Disagreements may be discussed afterward in a separate
adjudication step. Your original independent ratings
must be preserved.

\end{tcolorbox}

\end{document}